%% file: main.tex
\documentclass[10pt,twocolumn,letterpaper]{article}
\usepackage[pagenumbers]{cvpr}

\usepackage{graphicx}
\usepackage{booktabs}
\usepackage{amsmath,amssymb}
\usepackage{xcolor}
\usepackage{tikz}
\usetikzlibrary{positioning,arrows.meta}
\usepackage[font=small]{caption}
\usepackage{subcaption}

\newcommand{\myparagraph}[1]{\noindent\textbf{#1.}}
\newcommand{\methodname}{PanoPact\xspace}
\tikzset{flab/.style={font=\footnotesize, inner sep=0pt, align=right, anchor=east, xshift=-3pt},
         fhead/.style={font=\footnotesize, inner sep=0pt, anchor=base, yshift=2.5pt}}

\definecolor{cvprblue}{rgb}{0.21,0.49,0.74}
\usepackage[pagebackref,breaklinks,colorlinks,allcolors=cvprblue]{hyperref}

\def\confName{CVPR}
\def\confYear{2027}
\makeatletter
\def\abstract{%
   \iftoggle{cvprpagenumbers}{}{\thispagestyle{empty}}%
   \centerline{\large\bf Abstract}%
   \vspace*{6pt}\noindent%
   \it\ignorespaces%
}
\makeatother

\title{PanoPact: Grounding Video World Models with Panoramic Memory\vspace*{-8pt}
}

\author{\textbf{Victor Tipkemper}$^{1,*}$\quad \textbf{Nedko Savov}$^{2}$\quad \textbf{Luc Van Gool}$^{2}$\quad \textbf{Daniel Cremers}$^{1,3}$\quad \textbf{Xi Wang}$^{1,3,4}$\\[0.4em]
$^{1}$TUM\qquad $^{2}$INSAIT, Sofia University “St.~Kliment Ohridski”\qquad $^{3}$MCML\qquad $^{4}$University of Ulm}

\begin{document}
\twocolumn[{%
\renewcommand\twocolumn[1][]{#1}%
\maketitle
\begin{center}
  \vspace*{-12pt}%
  \captionsetup{type=figure,skip=4pt}%
  \includegraphics[width=0.955\textwidth]{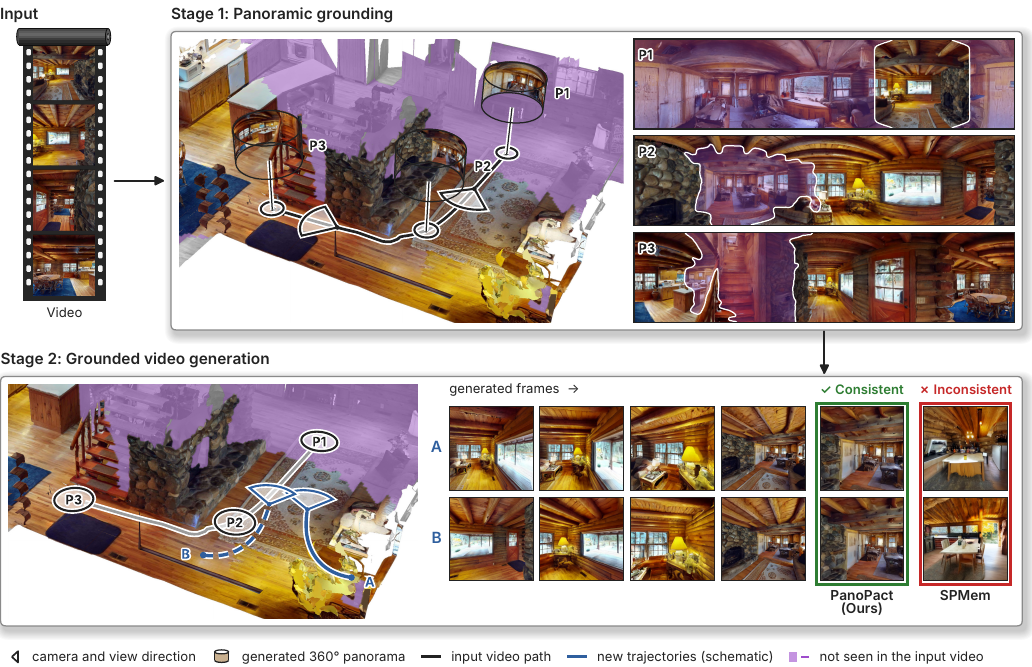}
  \captionof{figure}{\textbf{\methodname creates consistency across trajectories in previously unseen space.} Panoramic grounding generates panoramas P1--P3 that keep what the input video saw and fill in the rest. Grounded video generation then generates videos along new trajectories conditioned on these panoramas. Where trajectories A and B run 25\,cm apart through unseen space, \methodname shows the same room in both, while SPMem~\cite{wu2026spmem} with write-back, whose memory already holds A's frames when it generates B, shows two different ones.}
  \label{fig:teaser}
    \vspace{-1mm}%

\end{center}%
}]
{\renewcommand\thefootnote{*}\footnotetext{Corresponding author: \texttt{victor.tipkemper@tum.de}}}

\begin{abstract}
Video world models generate realistic walkthrough videos of diverse scenes, given input images or videos. Where the new camera looks at space the input never observed, models invent content, and a model that invents it independently for every video shows a different scene each time. Memories such as point-cloud caches or retrieved frames address this by carrying generated content from one video to the next, but they hold only what earlier videos happened to pass. We instead propose \methodname, which generates unobserved content once, before any new video, and stores it as panoramas. In a first stage, a video model turns one input video of an indoor scene into $360^\circ$ panoramas along its camera path, which reproduce what the video observed and fill in the rest. In a second stage, a video model generates videos along new camera paths conditioned on these panoramas. On held-out houses, two videos that pass through the same unobserved space agree at 32.9\,dB PSNR, against 19.4\,dB for the most consistent existing method, and remain the most consistent when the trajectories are shifted by up to 50\,cm (LPIPS 0.29 against 0.48). \methodname thus acts as a persistent scene memory and allows the video world model to show the same scene along different trajectories, even in space the input video never observed. \mbox{Project page: \href{https://panopact.github.io/}{panopact.github.io}.}
\end{abstract}

\section{Introduction}
\label{sec:intro}

Given a video or images of an indoor scene, video models can generate new videos of that scene along camera paths chosen by the user~\cite{ren2025gen3c,yu2024viewcraftertamingvideodiffusion,zhou2025stable,yu2025trajectorycrafter,bai2025recammaster}. One recording thereby becomes a scene that can be explored, either for a viewer who wants to look around a home or for an embodied agent that needs a simulator of a real building. Both return to rooms, and every such visit should show the same scene. We share this setting with these methods; what we add is that new videos must also agree with each other in space the input never observed.

Recent methods add a memory to keep generations consistent with a scene. Some store past frames and retrieve the most relevant ones by pose or field-of-view overlap as context for generation \cite{xiao2025worldmem, yu2025contextasmemory, li2025vmem}.
Other models lift observed frames into a point cloud and reproject it into the next camera \cite{ren2025gen3c,yu2024viewcraftertamingvideodiffusion}, and state-based
memories compress the history into a latent state~\cite{savov2025statespacediffuser}. All of these store
what was observed, or what one trajectory has generated so far. Regions the input never showed are generated by each trajectory, and writing them back lets later trajectories reuse them but does not ensure agreement. Two trajectories through the same unobserved room therefore fill it differently, and the scene is
consistent only where it was observed. Yet a world model should show the same room each time the camera enters it, whichever path it took.

Consistency in unobserved space can be obtained by generating that space and storing it such that every trajectory reads the same content. We store it as panoramic images. Panoramas have already been shown to ground video generation. Seoul World Model (SWM)~\cite{seo2026swm} conditions a video world model on street-view panoramas captured across a city, reprojecting the nearest one into the camera view. We build on panoramas for four reasons. They are sparse: a few images at known positions describe a whole scene. A panorama covers every direction from its position, so generating one fills all space visible from there in a single step. It remains an image, so it can ground a video model both through reprojection and as a reference that keeps appearance where depth is inaccurate. And a panorama can be replaced by a panoramic video, so the stored scene is not limited to static content.

However, panoramic images rarely exist outside of proprietary street-view datasets. Indoors, they would have to be captured deliberately at many positions throughout a scene. A video is much quicker to record and often already exists, but it observes only parts of the scene. We assume such a video with known camera poses and per-pixel depth.

Therefore, we propose \methodname, a two-stage pipeline closing this gap by generating panoramic images from such a video (\cref{fig:teaser}). In the first stage a video model takes this video and target positions and generates panoramic images there, each represented as eight $90^\circ$ perspective views at $45^\circ$ steps; we call this stage \emph{panoramic grounding}. It reproduces closely what the video observed and plausibly fills unobserved parts. The panoramas are generated one after another, each conditioned on the video and on those already generated.
In the second stage, which we call \emph{grounded video generation}, a video model generates videos along new camera trajectories, conditioned on the previously generated panoramic images.

We evaluate on held-out HM3D houses with pairs of trajectories that pass through the same space the input video never observed, either at identical poses or shifted by 10 to 50\,cm, and compare against GEN3C, SPMem, SEVA and Lyra 2.0, and against our pipeline with the unseen parts of the panoramas left empty. At identical poses our videos agree at 32.9\,dB in unobserved space, against 19.4\,dB for the strongest state-of-the-art method and 16.9\,dB without the fill, and they remain the most consistent under every shift. Storing generated content as panoramas thus gives a video world model a scene that stays the same whichever trajectory explores it.

Our contributions are the following:

\begin{itemize}\setlength\itemsep{0pt}
  \item Panoramas as a scene memory, generated from an input video. Unobserved content is filled in once, and every new video is conditioned on the same panoramas, so all of them show a consistent scene.
  \item A two-stage pipeline that realises this memory, in which panoramic grounding generates panoramas from one input video, keeping what it observed and filling in the rest, and grounded video generation conditions new videos on them.
  \item An evaluation of consistency between videos along different trajectories, at identical and shifted viewpoints, showing large gains over state-of-the-art methods.
\end{itemize}

\section{Related work}
\label{sec:related}

\myparagraph{Memory for video generation}
Memory keeps a scene consistent beyond the model's history. Without it, content that has left the history is generated again, and possibly differently, when a trajectory returns to it or a new trajectory begins. Compressed-state memories such as StateSpaceDiffuser~\cite{savov2025statespacediffuser} hold the history in a state of fixed size~\cite{po2025ssmworld,dalal2025ttt,gimworld2026}. Retrieval-based memories such as WorldMem~\cite{xiao2025worldmem}, Context-as-Memory~\cite{yu2025contextasmemory} and VMem~\cite{li2025vmem} store past frames and retrieve those relevant to the current view by pose or view overlap~\cite{chou2026captainsafari}; Lyra 2.0~\cite{shen2026lyra2} also stores per-frame geometry and adds every generated segment to its memory. 3D memories such as GEN3C~\cite{ren2025gen3c}, SPMem~\cite{wu2026spmem} and Voyager~\cite{huang2025voyager} lift frames into a point cloud or an RGB-D cache and render it into the next camera~\cite{yu2024viewcraftertamingvideodiffusion}. LiveWorld~\cite{duan2026liveworld} adds dynamic objects that keep evolving while out of view to a static 3D background. All of these hold what was observed, at most extended by the model's own output as a trajectory proceeds. Unobserved space is therefore filled during generation, and what a trajectory sees there depends on that trajectory, or on whichever trajectory reached it first.

\myparagraph{Video generation from reprojections}
Video models can follow a camera path given as a ray map~\cite{he2025cameractrl,he2025cameractrl2}, which conveys nothing about what the scene looks like. ReCamMaster~\cite{bai2025recammaster} instead conditions on the frames of the source video itself, and Stable Virtual Camera (SEVA)~\cite{zhou2025stable} on images, both leaving the geometry to the model. A stronger condition is a reprojection of known content into the target camera. ViewCrafter~\cite{yu2024viewcraftertamingvideodiffusion}, GEN3C~\cite{ren2025gen3c} and TrajectoryCrafter~\cite{yu2025trajectorycrafter} render a point cloud into each target frame, and LaRP~\cite{larp2026} reprojects latents instead of pixels, for inpainting one view from another. The reprojection can also serve as the starting point of sampling. SDEdit~\cite{meng2022sdedit} starts denoising from a noised guide image, and ArtiFixer~\cite{artifixer2026} starts from a rendering mixed with noise.

\myparagraph{Panoramas for video generation}
SWM~\cite{seo2026swm}, the basis of our grounded video generation, conditions autoregressive video generation on retrieved street-view images, which limits it to places that have been captured. Other models output panoramic video: 360DVD~\cite{wang2024360dvd} from text with optional motion guidance, Imagine360~\cite{tan2024imagine360} from a perspective video, PanoWorld~\cite{jiang2026panoworld} from a single image and a caption, and OmniRoam~\cite{omniroam2026} along a long path from an input image or video. Panorama generators such as MVDiffusion~\cite{tang2023mvdiffusion} and DiT360~\cite{feng2025dit360} can also complete one panorama at a time from known pixels. We instead complete several panoramas of one house from an incomplete reprojection of a video.

\myparagraph{Generated scene memory}
Generative 3D scene methods fill unobserved space in a mesh or Gaussian-splat representation~\cite{hoellein2023text2room,chung2023luciddreamer,yu2025wonderworld,worldlabs2025marble}. Any path through the result agrees by construction, because all paths share one fixed 3D model. ArtiFixer~\cite{artifixer2026} starts from captured views and extends a 3D reconstruction into unobserved space, which requires fitting that reconstruction to each scene. A whole-house panorama generator~\cite{panoworld2026house} generates panoramas one after another into a shared Gaussian cache, with the layout of unseen space given by a floor plan rather than by observations. Look Beyond~\cite{kang2025lookbeyond} generates one panorama from a single image to guide one trajectory; our panoramas preserve the observations of an input video across a house and are shared by many trajectories, which must agree where the video saw nothing. The concurrent Momentum~\cite{momentum2026} is closest to our two-stage structure and also builds on SWM~\cite{seo2026swm}. Its reference views start from true frames, and it generates how their motion continues over time. We generate the panoramas, including the space that the input video never observed.

\section{Methodology}
\label{sec:method}

\begin{figure*}[t]
  \centering
  \includegraphics[width=\textwidth]{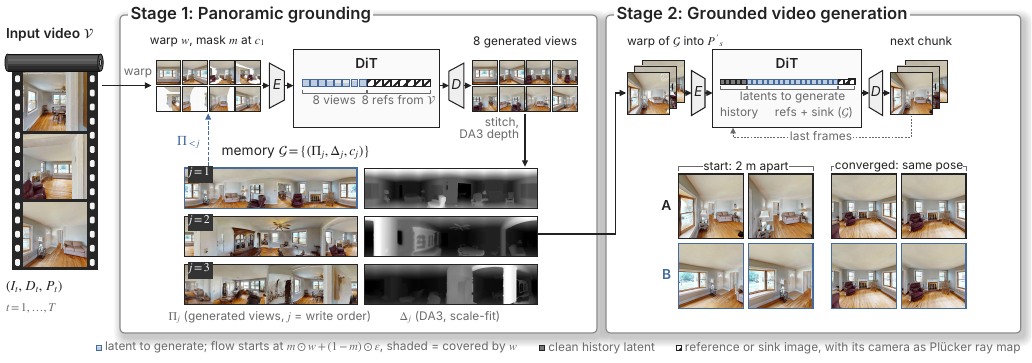}
  \caption{\textbf{Method overview.} \textbf{Stage 1:} panoramic grounding generates panorama $j$ as eight views: the input video $\mathcal{V}$ and the earlier panoramas $\Pi_{<j}$ are warped into the views, and eight frames of $\mathcal{V}$ enter as references. The views are stitched into $\Pi_j$, and its depth $\Delta_j$ is estimated with Depth Anything~3. \textbf{Stage 2:} grounded video generation warps $\mathcal{G}$ into each frame of a new trajectory $P'_s$ and generates the video chunk by chunk, with two references and a sink from $\mathcal{G}$; the last 17 frames of a chunk are the history of the next. Right: frames of two trajectories A and B that start 2\,m apart and converge to the same pose.}
  \label{fig:method}
  \vspace{-1mm}
\end{figure*}

\subsection{Problem setup}
The input is an RGB video, $\mathcal{V}=\{I_t\}_{t=1}^{T}$, that observes only part of a scene. Its camera poses $\{P_t\}$ and depth maps $\{D_t\}$, required for reprojection, are given as additional input or estimated from the video input. The output is any number of new videos along given camera trajectories $\{P'_s\}_s$, each given the true frames at the start of its trajectory as input (\cref{sec:trajgen}). New videos should agree with the input video where it saw the scene, and with each other where it did not. We call a pixel of a target frame \emph{seen} if the reprojection of the input video into that frame covers it, and \emph{unseen} otherwise.

\subsection{Our method \methodname}

We split this task into two stages (\cref{fig:teaser,fig:method}). \emph{Panoramic grounding} runs once per scene: it generates a set of \emph{grounding panoramas} $\mathcal{G}=\{(\Pi_j, \Delta_j, c_j)\}_{j=1}^{J}$, each a panorama $\Pi_j$ with its depth $\Delta_j$ at a position $c_j$ on the camera path of the input video. They keep what the video observed and fill in the rest. \emph{Grounded video generation} then runs once per new trajectory and produces a video conditioned on $\mathcal{G}$.

\subsection{Stage 1: panoramic grounding}
\label{sec:grounding}
Panoramic grounding generates the panoramas $\Pi_1,\dots,\Pi_J$ from the input video (\cref{fig:method}, left). We store and generate a panorama as eight perspective views with a $90^\circ$ field of view, taken by a level camera that turns by $45^\circ$ between views. Together they cover all horizontal directions, and $45^\circ$ up and down. We use a video generation model and generate the eight views as one clip, ordered by viewing direction like a camera panning around.

\myparagraph{Conditioning}
The input video reaches the model in two ways, following SWM~\cite{seo2026swm}. For \emph{geometric referencing}, we lift the pixels of every fifth frame to 3D with their depth and pose and splat them into each of the eight views, keeping the front-most point. We call the result a \emph{warp}; a validity mask marks the pixels it covers. Where the warp covers a view it is already close to the answer, so we start sampling from the warp on covered pixels and from noise elsewhere (\cref{sec:impl}). The warp places content at the right pixels, but loses detail where depth is inaccurate or a surface is occluded. We therefore also use \emph{semantic referencing}, which conditions the model on unwarped frames of the input video. Eight frames spread evenly over $\mathcal{V}$ are appended to the token sequence, each tagged with its pose as a Plücker ray map~\cite{he2025cameractrl}, so that every generated latent can attend to them. They keep the appearance that the warp loses, but carry no pixel alignment.

\myparagraph{Placement and sequential generation}
Panoramas are placed on the camera path of the input video, one at its first frame and then at intervals of $d$ along the path. Generated independently, each panorama would invent its own version of the unseen space. We therefore generate them one after another, starting with the panorama the video covers most. Panorama $\Pi_j$ is also conditioned on the earlier ones, $\Pi_{<j}$, warped into its views to fill only the holes the video leaves.

\myparagraph{Depth}
Grounded video generation warps the panoramas into new cameras, so each panorama needs depth. We estimate it with Depth Anything~3~\cite{da3}, run jointly on all views of up to three neighbouring panoramas and up to two further anchor panoramas with their known poses, so that the panoramas agree on depth. We correct its scale by the median ratio between known and estimated distances between panorama centres. On seen pixels, the known depth of the input video replaces the estimate. Next to them, we correct the estimate smoothly so that the depth does not jump between the two.

\subsection{Stage 2: grounded video generation}
\label{sec:trajgen}
Given the grounding panoramas $\mathcal{G}$ and a camera trajectory $P'_s$, grounded video generation produces the video along $P'_s$ chunk by chunk (\cref{fig:method}, right). Each chunk is conditioned on the end of the previous chunk, which keeps the motion continuous, and on the panoramas near its cameras, which supply the scene. The first chunk takes the true frames at the start of the trajectory, which are part of the input, as history; every later chunk takes the last frames generated before it.

\begin{table*}[t]
  \centering
    \caption{\textbf{Agreement between videos along two trajectories, and fidelity to the true scene, on 10 held-out houses} (\cref{sec:setup}). Agreement compares $A$ with $B$ at the same pose and with $C$ shifted by 10, 25 and 50\,cm, on unseen pixels. Fidelity is measured on seen pixels. Bold: best method.}
  \small
  \setlength{\tabcolsep}{7pt}
  \begin{tabular}{@{}lccccccc@{}}
    \toprule
    & \multicolumn{5}{c}{agreement, unseen pixels} & \multicolumn{2}{c}{fidelity, seen pixels} \\
    \cmidrule(lr){2-6}\cmidrule(l){7-8}
    & \multicolumn{2}{c}{same pose} & \multicolumn{3}{c}{shifted by, true geometry} & \multicolumn{2}{c}{against ground truth} \\
    \cmidrule(lr){2-3}\cmidrule(lr){4-6}\cmidrule(l){7-8}
    & & & 10\,cm & 25\,cm & 50\,cm & & \\
    method & PSNR$\uparrow$ & LPIPS$\downarrow$ & LPIPS$\downarrow$ & LPIPS$\downarrow$ & LPIPS$\downarrow$ & PSNR$\uparrow$ & LPIPS$\downarrow$ \\
    \midrule
    \multicolumn{8}{@{}l}{\emph{without write-back}} \\
    GEN3C~\cite{ren2025gen3c} & 15.52 & 0.503 & 0.529 & 0.541 & 0.556 & 16.87 & 0.511 \\
    SPMem~\cite{wu2026spmem} & 14.74 & 0.576 & 0.594 & 0.601 & 0.615 & 14.20 & 0.663 \\
    SEVA~\cite{zhou2025stable} & 14.60 & 0.533 & 0.503 & 0.514 & 0.556 & 15.34 & 0.544 \\
    Ours w/o fill & 16.90 & 0.528 & 0.550 & 0.549 & 0.566 & \textbf{18.73} & 0.416 \\
    \midrule
    \multicolumn{8}{@{}l}{\emph{with write-back}} \\
    SPMem + write-back & 14.84 & 0.598 & 0.606 & 0.596 & 0.601 & 13.35 & 0.699 \\
    Lyra 2.0~\cite{shen2026lyra2} & 19.42 & 0.272 & 0.308 & 0.395 & 0.482 & 13.27 & 0.612 \\
    \midrule
    \methodname (Ours) & \textbf{32.90} & \textbf{0.038} & \textbf{0.136} & \textbf{0.205} & \textbf{0.293} & 18.70 & \textbf{0.412} \\
    \bottomrule
  \end{tabular}
  \label{tab:headline}
\end{table*}

\myparagraph{Conditioning}
For every frame, the five panoramas nearest to its camera are warped into that frame. Two views of nearby panoramas, those facing the chunk's mean heading most closely, enter as semantic references. Following SWM, we add a virtual look-ahead sink: the view of the panorama nearest to the end of the chunk that faces the direction of travel. It is encoded like a reference and acts as a destination that the video moves towards.

\subsection{Implementation details}
\label{sec:impl}

\myparagraph{Backbone and sampling}
\label{sec:backbone}
Both stages are fine-tuned from Cosmos-Predict2.5-2B~\cite{nvidia2025predict25}. Its causal VAE compresses video $8\times$ spatially and $4\times$ temporally into 16 channels, and the first frame is encoded on its own, so a clip of $1+4k$ frames becomes $1+k$ latents. Its diffusion transformer is trained with rectified flow between the clean latent $x_0$ and noise $x_1=\epsilon$. We sample with 35 steps at $512\times512$, which gives $64\times64$ latents. The text prompt is fixed: grounded video generation uses one prompt, and panoramic grounding uses classifier-free guidance~\cite{ho2021cfg} at scale 4 between one pair of positive and negative prompts, the same for every scene. Panoramas are placed at intervals of $d=3.2$\,m.

\myparagraph{Clip layout}
In panoramic grounding, the eight views are frames of one clip. Since the VAE encodes four consecutive frames into one latent, views shown once each would share latents and blur into each other. We therefore show the first view once and repeat each of the other seven four times, so that every view gets its own latent: a clip of 29 frames and 8 latents. We take the last frame of each view as output. The token sequence holds these 8 latents and the 8 semantic references. In grounded video generation, a chunk has 85 frames, or 22 latents. Its first 17 frames, or 5 latents, are the history, so each chunk adds 68 new frames. The token sequence holds the 22 latents, the two semantic references and the sink.

\myparagraph{Conditioning inputs}
We append the VAE-encoded warp (16 channels) and the validity mask at latent resolution (1) to the network input; the new input weights are initialised to zero, so training starts from the pretrained model's behaviour. Both stages start the flow from $x_1 = m\odot w + (1-m)\odot\epsilon$, where $w$ is the encoded warp and $m$ the validity mask at latent resolution, so that covered latents start at the warp and uncovered ones at noise. Training uses the same start, and the network learns to correct the warp (seams, lighting, blur) instead of reproducing it. Each semantic reference, and the sink, is encoded by the VAE as a single frame, so it adds one latent to the sequence.

\myparagraph{Training}
Both stages are trained with learning rate ${2\cdot10^{-5}}$ and batch size 1. Each conditioning signal is dropped with probability 0.15, and all of them together with 0.05. For panoramic grounding, a training sample pairs a video with a panorama rendered on the same floor of the same scene, which the video covers by at least 30\%. The threshold applies to training only; at test time every panorama is generated. We train for 12\,500 iterations on about 1000 such pairs. For grounded video generation, we train on 800 HM3D scenes with true panoramas at one position per 4\,m$^2$. We first train for 3000 iterations, with the flow starting from noise and the warp taken from the nearest panorama. We then fine-tune for 2000 iterations with the warp fusing five panoramas and the flow starting from the warp. A quarter of the fine-tuning clips are real house-tour videos~\cite{celen2025housetour} without grounding, which keep the model's appearance closer to real footage.

\section{Experiments}
\label{sec:exp}

Our claim is that videos along different trajectories show the same content in space the input video never observed, while staying close to the real scene where it was observed. To judge the second part, we choose to work with 3D reconstructed scenes of real interiors to be able to render true frames from arbitrary poses, since a recorded video alone cannot provide that.  To test consistency, two trajectories $A$ and $B$ start in different places and converge to identical poses; a third, $C$, ends parallel to $A$ at a small offset.

\begin{figure*}[t]
  \centering
  \begin{tikzpicture}
    \node[anchor=south west, inner sep=0] (im) at (0,0)
      {\includegraphics[width=\dimexpr\textwidth-1.45cm\relax]{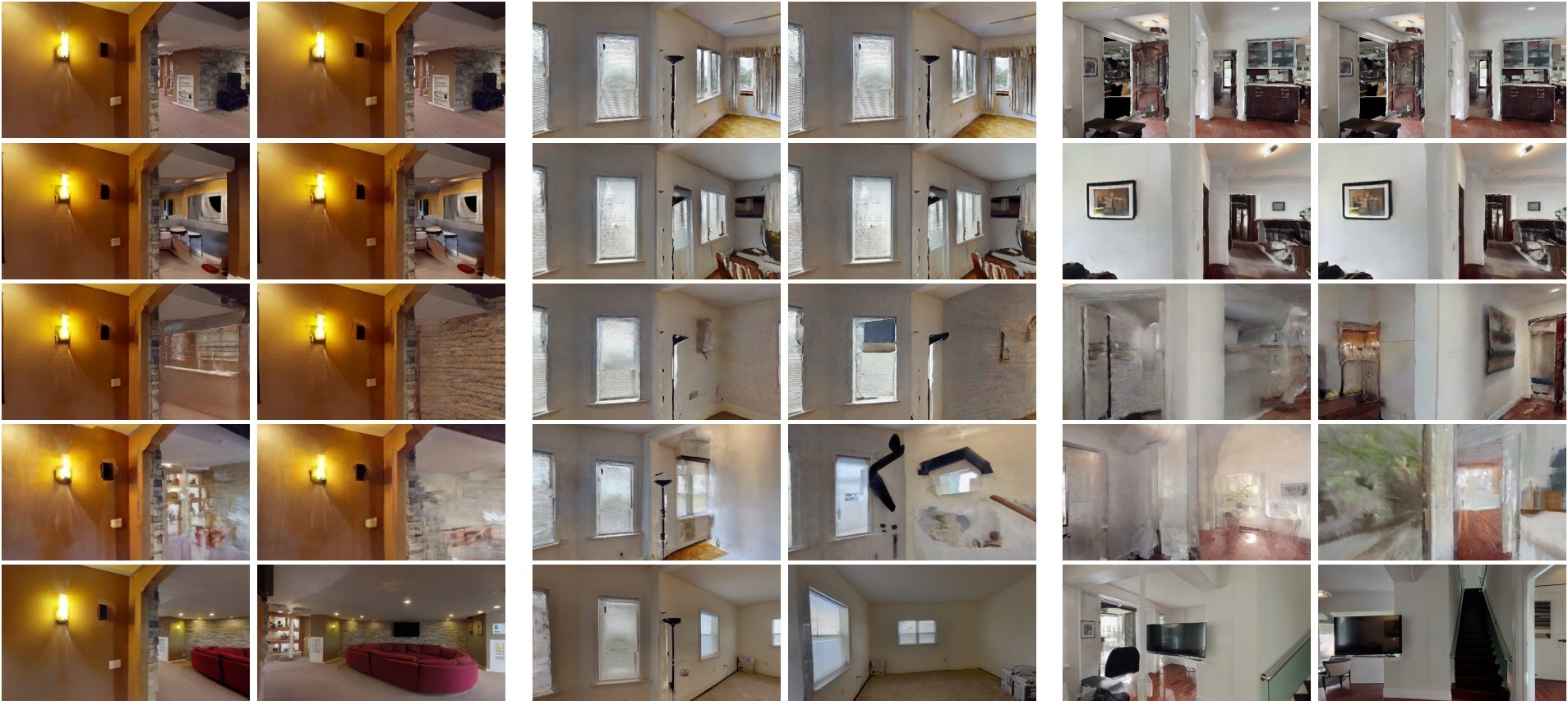}};
    \begin{scope}[x={(im.south east)}, y={(im.north west)}]
      \foreach \x/\l in {0.0799/A, 0.2429/B, 0.4185/A, 0.5815/B, 0.7565/A, 0.9195/B}
        \node[fhead] at (\x, 1) {$\l$};
      \node[flab] at (0, 0.9010) {Ground\\Truth};
      \node[flab] at (0, 0.6994) {PanoPact\\(Ours)};
      \node[flab] at (0, 0.4988) {Ours\\w/o fill};
      \node[flab] at (0, 0.2984) {GEN3C};
      \node[flab] at (0, 0.0979) {Lyra 2.0};
    \end{scope}
  \end{tikzpicture}
  \caption{\textbf{Trajectories $A$ and $B$ at the same pose}, at the first frame of the shared segment. In the left and middle examples the input video saw part of the frame; the right one is almost entirely unseen. In unseen space, ours shows the same room in $A$ and $B$, while Ours w/o fill, GEN3C and Lyra 2.0 show different content. SPMem, with and without write-back, and SEVA behave like GEN3C (\cref{tab:headline}).}
  \label{fig:identical}
\end{figure*}
\subsection{Setup}
\label{sec:setup}

\myparagraph{Data}
We use the Habitat-Matterport 3D dataset (HM3D)~\cite{ramakrishnan2021hm3d}\footnote{Used under the \href{https://matterport.com/legal/matterport-end-user-license-agreement-academic-use-model-data}{Matterport End User License Agreement for Academic Use of Model Data}.}, which contains textured meshes of real building interiors, and render with Habitat~\cite{savva2019habitat}. This gives a true image and depth at any pose, so every generated frame can be compared with the ground truth. Of its 900 publicly released scenes, 800 are used for training and 100 are held out, and all results are on held-out houses that neither stage was trained on.

We evaluate on 22 held-out houses. The input is an 85-frame video over about 6.5\,m of camera path, rendered at $512\times512$ with a $90^\circ$ field of view, from which we generate panoramas. The video covers 24 to 96\% of a panorama, 65\% on average. All trajectories are random, smooth camera paths on the scene's navigation mesh at about 1.25\,m/s.

\myparagraph{Trajectory pairs}
\enlargethispage{\baselineskip}To test whether new videos show the same content, we sample one to three pairs of trajectories per house and generate a video along each. Every trajectory has 85 frames, a single chunk, of which the first 17 are true history frames. The two trajectories of a pair, $A$ and $B$, start at least 1.5\,m apart and converge so that their last 30 frames have identical poses. These frames can be compared pixel by pixel, without reprojection or estimated geometry. We also use trajectories $C$ that start away from $A$, but whose last 30 frames run parallel to $A$ at a distance of 10, 25 or 50\,cm, with the same viewing direction. The baselines are expensive to run, so all comparisons use 10 of these houses (27 pairs). Of these, 19, 18 and 14 pairs have a trajectory $C$ at 10, 25 and 50\,cm.

\myparagraph{Metrics}
\emph{Agreement} measures whether two videos, $A$ and $B$, show the same content: PSNR and LPIPS~\cite{zhang2018lpips} between their generated frames, averaged over the 30 shared frames, on unseen pixels for which our panoramas hold content. All methods are scored on this same region. \emph{Fidelity} compares generated frames with the true frame at the same pose, on seen pixels of the 30 shared frames, again with PSNR and LPIPS. It measures whether a method reproduces what the input video showed instead of replacing it with new content. PSNR favours smooth output over sharp but wrong content, so we use it alongside LPIPS. Scores are averaged over the pairs of a house and then over houses, so that every house counts equally.

\myparagraph{Baselines}
We compare our full pipeline with the same pipeline in which the unseen parts of the panoramas are left empty, which we call \emph{Ours w/o fill}; it receives only what the input video saw and generates unseen space during each trajectory. GEN3C~\cite{ren2025gen3c} is a 7B video model conditioned on a point cloud rendered into each target camera. We build this cloud from the input video with its depth, so GEN3C receives everything the input video saw and, like Ours w/o fill, must generate unseen space during each trajectory. Additionally, we compare with SPMem~\cite{wu2026spmem}, a 5B video model with point-cloud memory, to which we give the same point cloud as GEN3C, and with Stable Virtual Camera (SEVA)~\cite{zhou2025stable}, a 1.3B diffusion model that generates new views from images with poses. We give it 15 frames spread over the input video. Two further baselines write generated frames back into their memory, conditioning $B$ on what the previous video $A$ generated. Lyra 2.0~\cite{shen2026lyra2} is a 14B video model that keeps a spatial memory of past frames with per-frame 3D geometry, retrieves the frames most relevant to each new viewpoint, and adds every generated segment to that memory. We seed this memory with the input video and its depth, generate $A$, and then generate $B$ with $A$'s frames in memory. SPMem can do the same in its streaming mode, which we run in the same order (\emph{SPMem + write-back}). Every baseline receives the same true start frames as ours and runs at its native resolution with its released sampling settings; scoring at native resolution leaves the ranking on seen pixels unchanged.

\begin{table*}[t]
  \centering
    \caption{\textbf{Agreement between $A$ and $C$ at a viewpoint shift}. Compared in three ways, on pixels unseen in both frames. Baselines are compared under true geometry in \cref{tab:headline}. Bold: best method.}
  \small
  \setlength{\tabcolsep}{6pt}
  \begin{tabular}{@{}lccccccccc@{}}
    \toprule
    & \multicolumn{3}{c}{no alignment, LPIPS} & \multicolumn{3}{c}{true geometry, PSNR} & \multicolumn{3}{c}{stored depth, PSNR} \\
    \cmidrule(lr){2-4}\cmidrule(lr){5-7}\cmidrule(l){8-10}
    method & 10\,cm & 25\,cm & 50\,cm & 10\,cm & 25\,cm & 50\,cm & 10\,cm & 25\,cm & 50\,cm \\
    \midrule
    Ours w/o fill & 0.580 & 0.610 & 0.634 & 16.80 & 14.78 & 14.99 & 16.70 & 15.11 & 15.01 \\
    \methodname (Ours) & \textbf{0.236} & \textbf{0.410} & \textbf{0.547} & \textbf{20.47} & \textbf{18.15} & \textbf{16.16} & \textbf{27.51} & \textbf{26.65} & \textbf{25.13} \\
    \midrule
    Ground Truth & 0.205 & 0.372 & 0.482 & 32.37 & 31.88 & 31.13 & 22.43 & 19.52 & 17.60 \\
    \bottomrule
  \end{tabular}

  \label{tab:aligned}
\end{table*}
\subsection{Consistency across trajectories}
\label{sec:consistency}

Our pipeline generates videos that are consistent with each other along new trajectories (\cref{tab:headline}). The methods that generate the unseen part of the house independently for every trajectory agree at 14.60 to 16.90\,dB on unseen pixels. Write-back does not close the gap. SPMem agrees at 14.84\,dB with $A$'s frames in memory, against 14.74\,dB without, and Lyra 2.0, the most consistent baseline, reaches 19.42\,dB. \methodname generates the unseen part once, before any video, and its two videos agree at 32.90\,dB, above every baseline in each of the 10 houses. \cref{fig:identical} shows the first frame of the shared segment, where both of our videos show the same room, while Ours w/o fill, GEN3C and Lyra 2.0 show different content in $A$ and $B$, although the frames are generated at exactly the same pose. Lyra 2.0's videos approach each other only late in the shared segment (whole-frame agreement 15.2\,dB at its first frame, 24.0\,dB at its last; ours 30 to 31\,dB throughout). Where the input video saw the scene, most methods keep that content (\cref{fig:identical}, left half of the middle example), while the two write-back methods have the lowest seen-pixel PSNR (\cref{tab:headline}).

At identical poses both of our videos receive nearly the same warp, so high agreement is expected once content is stored and the generator follows it. Both are needed: with write-back, $A$'s frames at exactly these poses are in $B$'s memory, and SPMem retrieves them for 79\% of $B$'s keyframes, but its generator follows the retrieved content only loosely and the two videos still disagree. On Replica~\cite{straub2019replica}, a second dataset that neither stage was trained on, the same protocol gives 29.2\,dB for ours against 13.2\,dB without the fill (3 scenes, 8 pairs).

\subsection{Viewpoint shift}
\label{sec:shift}

\begin{figure}[t]
  \centering
  \begin{tikzpicture}
    \node[anchor=south west, inner sep=0] (im) at (0,0)
      {\includegraphics[width=\dimexpr0.95\linewidth-1.45cm\relax]{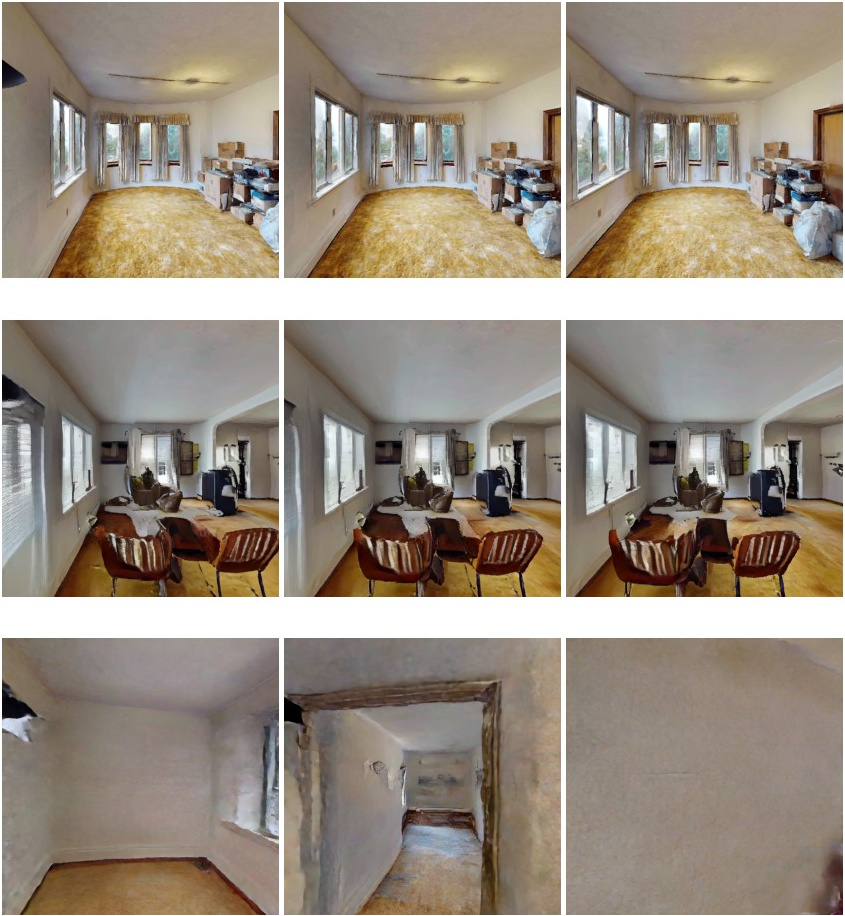}};
    \begin{scope}[x={(im.south east)}, y={(im.north west)}]
      \node[fhead] at (0.1657, 1) {$A$};
      \node[fhead] at (0.4994, 1) {$C$, 25\,cm};
      \node[fhead] at (0.8331, 1) {$C$, 50\,cm};
      \node[flab] at (0, 0.8477) {Ground\\Truth};
      \node[flab] at (0, 0.4825) {PanoPact\\(Ours)};
      \node[flab] at (0, 0.1157) {Ours\\w/o fill};
    \end{scope}
  \end{tikzpicture}
  \caption{\textbf{Trajectories $A$ and $C$ at the same frame}, looking mostly into space the input video never saw. Ours shows the same generated room at every shift, while Ours w/o fill shows different content each time.}
  \label{fig:shift}
\end{figure}

A new trajectory will rarely have exactly the same poses, so we compare $A$ with the shifted trajectory $C$ in three ways. Because the camera has moved, even the true frames at the poses of $A$ and $C$ differ, so we score them as a reference. First, we compare the frames directly, to ask whether the two videos look alike. We use LPIPS here, because PSNR favours smooth output. Up to 25\,cm, our videos differ about as little as true frames do (\cref{tab:aligned}), so the difference is about what the camera shift alone would cause (\cref{fig:shift}). At 50\,cm ours falls behind the true frames, but it stays ahead of Ours w/o fill at every shift. Lyra 2.0 fails in a different way. At 25 and 50\,cm its videos are more alike than true frames (LPIPS 0.21 and 0.22 against 0.37 and 0.48), because its frames along $C$ are not visibly shifted to the side but appear to be generated from $A$'s viewpoint. To a viewer they therefore look consistent, but they are not where the camera pose would put them.

Second, we reproject $A$ into $C$ with the true geometry of the house, to ask whether the content sits where the real house would put it (\cref{tab:aligned}). Even the true frames reach only 31 to 32\,dB, because reprojection resamples pixels and is inexact at depth edges, so this is the ceiling of the comparison. Our gain over Ours w/o fill is 3.7 and 3.4\,dB at 10 and 25\,cm and shrinks to 1.2\,dB at 50\,cm, and ours stays far below the true frames at every shift. Against all other methods, which \cref{tab:headline} compares in LPIPS, ours agrees best at every shift (0.136 to 0.293, against 0.308 to 0.482 for Lyra 2.0, the strongest baseline), also when all unseen pixels are scored instead of only those our panoramas cover. Against Lyra 2.0 the same holds in PSNR (20.5, 18.2 and 16.2\,dB against 16.9, 15.2 and 14.1\,dB). As the filled parts are generated, our videos show a plausible room but not the true one, so the true geometry places it wrongly.

Third, we therefore reproject $A$ into $C$ with the depth stored in our panoramas, which matches the generated content, to determine whether the videos are consistent with the generated panoramas. This favours ours, which is generated from that depth. Ours then agrees at 25 to 28\,dB at every shift, against 15 to 17\,dB for Ours w/o fill. New videos therefore stay consistent with the stored scene at every shift, but the stored scene departs from the real house as the shift grows, because its fill sits at estimated depth.

\subsection{Fidelity to the true house}
\label{sec:fidelity}

We report fidelity separately on seen and unseen pixels. On seen pixels (\cref{tab:headline}), ours is level with Ours w/o fill and above every other baseline, so filling unseen space costs nothing where the input video saw the scene. On unseen pixels, no method can know the true room, and all are far from it (11.8 to 12.9\,dB).

\begin{table}[t]
  \centering
  \caption{\textbf{Distance to the ground-truth frames at the same poses on 10 held-out houses}, lower is better. Patches are $128\times128$ crops that lie at least 90\% in unseen space; frames are whole. Ground-truth frames compared with each other score a KID of 18.0 on patches and 20.3 on whole frames. Bold: best method.}
  \small
  \begin{tabular}{@{}lcccc@{}}
    \toprule
    & \multicolumn{2}{c}{KID $\times 10^3$} & \multicolumn{2}{c}{FID} \\
    \cmidrule(lr){2-3}\cmidrule(l){4-5}
    method & patches & frames & patches & frames \\
    \midrule
    Ours w/o fill & 86.3 & \textbf{14.9} & 142.4 & 54.4 \\
    \methodname (Ours) & \textbf{47.8} & 16.3 & \textbf{108.6} & \textbf{51.8} \\
    \bottomrule
  \end{tabular}
  \label{tab:kid}
\end{table}

The agreement does not come from less detailed content (KID~\cite{binkowski2018kid}, which unlike FID~\cite{heusel2017fid} is unbiased for small sample sizes, \cref{tab:kid}). On patches in unseen space, where the two differ, ours is closer to the true frames than Ours w/o fill (KID difference $-38.5$, 95\% CI $-58.7$ to $-23.6$). On whole frames the two are tied, at about the level of true frames compared with each other, so whole-frame KID does not separate them.

\subsection{Ablations}
\label{sec:ablations}

\myparagraph{Sequential generation}
To measure the effect of sequential generation (\cref{sec:grounding}), we also generate the panoramas of our main experiment independently and compare how well two panoramas of a house agree on space both of them invented, reprojecting one into the other with its stored depth. Generated in sequence, they agree at 21.17\,dB, 5.9\,dB more than independently (15.31\,dB), while on seen space both score almost the same (19.8 against 19.5\,dB).

\myparagraph{Quality of the panoramas}
Panoramic grounding keeps what the input video saw and invents the rest. Across our 66 panoramas, seen parts reach 23.3\,dB against the true panorama, above the 21.8\,dB of the warp they start from, so the model improves on its input. Filled parts reach 12.8\,dB: like the unseen parts of the videos (\cref{sec:fidelity}), they show a plausible room, not the true one. Downstream, the videos agree as well on our generated panoramas as on true panoramas with true depth (32.9 against 30.8\,dB), and replacing our estimated depth by the true depth changes fidelity by less than 0.1\,dB without raising agreement. At identical poses, neither the generated content nor its estimated depth therefore limits consistency.

\subsection{Dynamic scenes}
\label{sec:dynamic}
\begin{figure}[t]
  \centering
  \begin{tikzpicture}
    \node[anchor=south west, inner sep=0] (im) at (0,0)
      {\includegraphics[width=\dimexpr\linewidth-1.45cm\relax]{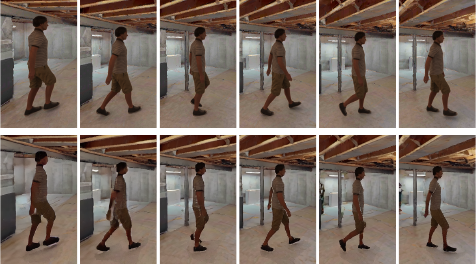}};
    \begin{scope}[x={(im.south east)}, y={(im.north west)}]
      \foreach \x/\l in {0.0810/2.5, 0.2487/2.8, 0.4161/3.1, 0.5838/3.4, 0.7516/3.7, 0.9188/4.0}
        \node[fhead] at (\x, 1) {\l\,s};
      \node[flab] at (0, 0.7571) {Ground\\Truth};
      \node[flab] at (0, 0.2428) {PanoPact\\(Ours)};
    \end{scope}
  \end{tikzpicture}
  \caption{\textbf{A walking person in the stored panorama.} Ground Truth (top) and ours (bottom) along a camera path that differs from the input video, cropped around the person.}
  \label{fig:dynamic}
\end{figure}
A panorama can be replaced by a panoramic video, so the stored scene can also hold moving content. We test this with a person crossing a room (\cref{fig:dynamic}). Panoramic grounding generates the room once from the input video. To test the memory alone, we then update the stored panoramas over time: the person observed in the input video is reprojected into them at every time step, using the true mask and depth. A video along a new camera path then shows the person moving through the generated room as stored in the panoramas, although both models were trained on static scenes only. Panoramic grounding does not yet generate moving content itself, which requires fine-tuning on dynamic scenes.

\section{Conclusion}
\label{sec:conclusion}
We presented \methodname, a two-stage approach that grounds video generation in panoramas generated from one input video. Panoramic grounding preserves observed content and completes unobserved regions once, and every new video is conditioned on the result. Since panoramic grounding only needs views with known camera poses and depth, a few multi-view images (\eg, 4, 8 or 16) could in principle replace the input video. On held-out houses, videos along different trajectories agree in space the input never observed, at identical and at nearby viewpoints, far more than with any compared method.

Our models are fine-tuned mainly on HM3D and the external baselines are not, so those comparisons reflect training data and model capacity as well as memory design. All scenes are rendered reconstructions with true depth and poses, so performance on real captured video remains untested. The baselines are strong video models. SEVA and Lyra 2.0 generate unseen content that looks about as realistic as ours, but not the same content for different trajectories. Whether a larger backbone, such as Lyra 2.0's 14B, makes our pipeline more realistic remains open. Finally, both models are trained on static scenes only.

Improving the joint consistency of panoramic appearance and depth, and fine-tuning both stages on dynamic scenes (\cref{sec:dynamic}), are promising directions for future work. 

\section{LLM Usage Statement}
Claude Code (Anthropic) was used for generating code, plotting scripts and
figures, submitting and monitoring cluster jobs, and iteratively drafting and
revising the text. The research question, the two-stage design and the choice
of experiments, controls and baselines are our own. We did not use generative
models to create our datasets. All interpretations and claims in this paper
are ours, and we take full responsibility for the content.

{
    \small
    \bibliographystyle{ieeenat_fullname}
    \bibliography{main}
}

\clearpage
\appendix
\section*{Appendix}
\pdfbookmark[1]{Appendix}{appendix}

\input{sec/appendix}

\end{document}

%% file: sec/appendix.tex
This appendix contains more detailed information about methodology (\cref{supp:method}), the experimental setup and evaluation protocol (\cref{sec:setupsupp}) as well as additional results (\cref{sec:results}).

\section{Method}
\label{supp:method}

Both stages start from the same pretrained model and share the changes to its input (\cref{sec:backbone_supp}).

\subsection{Backbone and network input}
\label{sec:backbone_supp}
\myparagraph{Network input}
The pretrained video-to-world network takes 18 channels per latent: 16 for the noisy latent, one conditioning-frame mask and one padding mask. We insert the 16-channel VAE latent of the warp and its validity mask after the noisy latent, giving 35 channels (latent 16, warp 16, warp mask 1, conditioning mask 1, padding 1).

\myparagraph{Validity mask at latent resolution}
The validity mask of the warp is reduced to the latent grid the way the VAE compresses the video: averaged over each $8\times8$ pixel block and over the four frames of a latent (the first latent holds the first frame alone). Each latent thus carries the fraction of its pixels the warp covers, between 0 and 1. Before encoding, the holes of the warp image are filled by push--pull interpolation; the mask refers to the pixels before filling. The same mask $m$ sets the start of the flow, $x_1 = m\odot w + (1-m)\odot\epsilon$ (\cref{sec:impl}).

\myparagraph{References and sink}
Each reference, and the sink, is one latent frame with 23 channels: its 16-channel VAE latent, one channel that marks a real (not padded) slot, and the 6-channel Plücker ray map of its camera (direction and moment of the ray through each latent pixel), expressed in the camera of the first frame of the clip. References and sink have their own patch embeddings, initialised from the pretrained one. The latent channels are copied, the slot channel takes the weights of the conditioning-frame mask, and the ray-map channels start at zero. Their tokens are appended to the video tokens as extra time steps, receive the same noise level as the video, and are removed from the output.

\myparagraph{Camera encoding in grounded video generation}
\enlargethispage{2\baselineskip}Grounded video generation also encodes the camera of every latent. A small convolutional encoder (a $3\times3$ convolution, a $2\times2$ patch convolution and a $1\times1$ convolution, 256 hidden channels) maps the Plücker ray maps of the four frames of a latent, relative to the first camera of the chunk, to token space and adds the result to the video tokens. The same encoder adds the ray map of each reference and of the sink to their tokens. Its last layer is initialised to zero, so training starts from the network without it. The rotary position embedding gives every token a temporal position. With $v$ as the position of the last video latent, the two references are appended at $v+50$ and $v+51$ and the sink at $v+5$, as in SWM~\cite{seo2026swm}, so that the references read as distant context and the sink as the near future.

\subsection{Panoramic grounding}
\myparagraph{Storage and sequential generation}
A panorama is stored as its eight generated views ($512\times512$, $90^\circ$ field of view) with one depth map per view. Where the input video leaves holes in the warp of a later panorama, the nearest earlier panorama fills them first, then the farther ones.

\myparagraph{Depth}
We run Depth Anything~3 (DA3NESTED-GIANT-LARGE-1.1) on groups of three consecutive panoramas, all eight views of each with their poses, plus up to two neighbouring panoramas as anchors whose depth is not kept. Its scale is set by the median, over pairs of panoramas more than 0.5\,m apart, of the ratio between the predicted and the known distance of their centres; the predicted centre of a panorama is the mean of its eight view centres.

\myparagraph{Text prompts}
Both stages use a fixed text prompt, the same for every scene. Grounded video generation uses ``an indoor room'' without guidance. Panoramic grounding uses classifier-free guidance at scale 4 between the positive prompt
\begin{quote}\small
``A real photograph of an indoor room, a 360-degree panorama. A furnished, lived-in home interior with natural lighting, realistic materials and sharp details, photorealistic.''
\end{quote}
and the negative prompt
\begin{quote}\small
``ugly, blurry, smeared, low resolution, grainy texture, pixelated, distorted geometry, poorly lit, over-saturated, washed out colors, cartoon, 3D render, CGI, video game, low-poly, synthetic scan texture, melted objects''.
\end{quote}

\myparagraph{Training data}
Panoramic grounding is trained on 96 HM3D training scenes. Targets are true panoramas, rendered at one position per 4\,m$^2$. Inputs are random walks on the navigation mesh, 120 frames, with the camera of our evaluation ($512\times512$, $90^\circ$, 1.5\,m above the floor) and true depth. Each panorama is paired with up to eight walks on the same floor that pass within 4\,m of it. The warp uses up to 24 frames of the walk within 4\,m of the panorama, and the eight references are spread over the same frames. We keep the pairs whose warp covers at least 30\% of the panorama.

\subsection{Grounded video generation}
\myparagraph{Reading the panoramas}
In training, the five reprojections are fused by a soft depth test: a pixel averages the colours of all samples within 2\% of the front-most depth. At inference, where several panoramas cover a pixel, the nearest one provides it and the others fill only its holes to avoid artefacts by faulty depth estimation.

\myparagraph{Training data}
Training clips are rendered on the fly in the 800 HM3D training scenes, a new scene for each clip: a smooth random trajectory on the navigation mesh (a random walk with limited turns, smoothed, the camera looking along the path), 85 frames, with the camera of our evaluation. The panoramas are true panoramas with true depth at one position per 4\,m$^2$, and the first 17 frames are the true history. In the 2000 fine-tuning iterations, a quarter of the clips are real house-tour videos~\cite{celen2025housetour}, which have no panoramas. The camera encoder (\cref{sec:backbone_supp}) is trained in this phase, starting from zero.

\subsection{Optimization and sampling}
All weights of the network are trained, without adapters. Training follows the rectified-flow recipe of the pretrained model: flow times are drawn from a logit-normal distribution with shift 5, with the loss weighting of its released configuration. We use AdamW ($\beta_1=0.9$, $\beta_2=0.999$, $\epsilon=10^{-8}$, weight decay $10^{-3}$) with learning rate $2\cdot10^{-5}$, warmed up linearly over the first 100 iterations and then effectively constant, gradient clipping at norm 0.1, batch size 1 without gradient accumulation, and bfloat16 mixed precision. Each training phase starts a new optimizer from its initial checkpoint. An exponential moving average of the weights is kept, but all results use the trained weights. Sampling uses the UniPC multistep solver for flow models with shift 5 and 35 steps.

\subsection{Compute}
Both stages train on a single 48\,GB GPU (RTX A6000, RTX 6000 Ada or A40). Panoramic grounding takes about 33 GPU hours for its 12\,500 iterations, grounded video generation about 50 GPU hours for its 3000 plus 2000 iterations. On an A40, sampling one panorama (35 steps with guidance) takes about 100\,s, and one 85-frame chunk (35 steps) about 175\,s.

\section{Experimental setup}
\label{sec:setupsupp}

\subsection{Evaluation protocol}
\label{sec:protocol}

\myparagraph{Houses and input video}
For evaluation, we chose 22 held-out HM3D houses randomly, whose main floor has at least 50\,m$^2$, and in whose renders (input video and all trajectories) at most 5\% of the pixels show no surface, \eg holes in the scan. The input video consists of 85 frames ($512\times512$, $90^\circ$ field of view, camera 1.5\,m above the floor). Panoramas are placed along its path at intervals of $d$ (\cref{sec:impl}), three per input. All comparisons with baselines use the first 10 of these houses (27 pairs).

\myparagraph{Trajectory pairs}
Trajectory $A$ is sampled on the navigation mesh within 2.5\,m of the input path. Its start must be at least 90\% seen by the input video, so that the true history frames show observed space, and its last 30 frames at most 85\% seen, with at least 20\% of their pixels unseen by the input video but covered by the panoramas. By this it is ensured that every method starts from observed content, while the 30 scored frames look largely into space the input video did not see, so that agreement measures consistency of generated content rather than reproduction of the input, on a region large enough to score.

Trajectory $B$ follows a few frames of the input path, before converging towards $A$ and thus creating the shared segment (frame 55). From there on, $A$ and $B$ follow identical poses. Both trajectories start at least 1.5 m apart and have limited turning speeds of at most $15^\circ$ per frame.

\myparagraph{Shifted trajectories}
Trajectory $C$ starts like $B$ with a sideways translation introduced 24 frames before the shared segment, running parallel to $A$ from frame 55. A shift is dropped if any of its poses leaves the navigation mesh; this leaves 19, 18 and 14 pairs at 10, 25 and 50\,cm on the 10 houses.

\myparagraph{Regions}
All methods generate with a $90^\circ$ horizontal field of view, but at different aspect ratios (GEN3C $1280\times704$, ours square), so their vertical fields of view differ. We score every method on the field of view they all share: $90^\circ$ wide and $58^\circ$ tall, which is GEN3C's full frame, or $512\times282$ pixels at our width (the \emph{common view}). Unseen pixels are those outside the warp of the input video but inside the warp of our panoramas with their stored depth; this region is computed per pair and used for every method.

\myparagraph{Agreement and fidelity}
Agreement compares the generated frames of $A$ and $B$; fidelity compares each of them with the true frame at the same pose and averages over $A$ and $B$. Both are computed per frame on the seen or unseen pixels and averaged over the frames; frames with fewer than 500 pixels in the region are skipped. PSNR uses the mean squared error over the region's pixels, with colours in $[0,1]$. LPIPS (AlexNet) and SSIM ($7\times7$ window, averaged over the colour channels) are computed as per-pixel maps and averaged over the region. Scores are averaged over the pairs of a house, then over houses.

\myparagraph{Reprojection at a shift}
To compare $A$ and $C$ at a shift, we map $A$'s frame into $C$'s camera. Each pixel of $C$ is lifted to 3D with its depth (the true mesh depth, or the depth stored in our panoramas), projected into $A$, and $A$'s colour is interpolated there. Pixels hidden from $A$, whose depth differs from $A$'s by more than 5\%, are dropped. The true frames mapped the same way give the ceiling of the true-geometry comparison (\cref{tab:aligned}).

\myparagraph{KID and FID}
\enlargethispage{\baselineskip}We compute KID and FID between generated frames and the true frames at the same poses, with the standard Inception-v3 features. Patches are $128\times128$ crops that lie at least 90\% in unseen space, from frames 55--84; whole frames are the central square of the common view, from frames 17--84. As $A$ and $B$ have identical poses on frames 55--84, those frames are taken once, from $A$. KID uses the standard cubic polynomial kernel and is computed once on all frames, not averaged over random subsets. The reference values in \cref{tab:kid}, true frames compared with each other, compare the true frames of one half of the houses with those of the other half.

\begin{table}[t]
  \centering
  \caption{\textbf{Agreement between $A$ and $B$ at identical poses.} Ours agrees best in every metric, on unseen and seen pixels.}
  \footnotesize
  \setlength{\tabcolsep}{4pt}
  \begin{tabular}{@{}l c cc@{}}
    \toprule
    & unseen & \multicolumn{2}{c}{seen} \\
    \cmidrule(lr){2-2}\cmidrule(l){3-4}
    method & SSIM$\uparrow$ & PSNR$\uparrow$ & LPIPS$\downarrow$ \\
    \midrule
    \multicolumn{4}{@{}l}{\emph{without write-back}} \\
    GEN3C & 0.569 & 20.36 & 0.306 \\
    SPMem & 0.581 & 16.47 & 0.473 \\
    SEVA & 0.459 & 15.65 & 0.464 \\
    Ours w/o fill & 0.494 & 24.72 & 0.211 \\
    \midrule
    \multicolumn{4}{@{}l}{\emph{with write-back}} \\
    SPMem + write-back & 0.568 & 15.64 & 0.599 \\
    Lyra 2.0 & 0.711 & 18.95 & 0.318 \\
    \midrule
    \methodname (Ours) & \textbf{0.958} & \textbf{33.23} & \textbf{0.051} \\
    \bottomrule
  \end{tabular}
  \label{tab:moreagreement}
\end{table}

\subsection{Baselines}
\label{sec:baselines}

Every baseline receives the true frames 0--16 of the trajectory and its full camera path, and runs its released code and sampling settings.

\myparagraph{GEN3C~\cite{ren2025gen3c}}
All 85 frames of the input video are unprojected with their true depth into one point cloud (2\,cm voxels), which is rendered along each trajectory as GEN3C's cache. Trajectories are padded to GEN3C's 121 frames by holding the last pose; frames 0--84 are kept.

\myparagraph{SPMem~\cite{wu2026spmem}}
Like GEN3C, SPMem is conditioned on the point cloud of the input video, rendered along the trajectory, here at its resolution of $720\times480$. It generates frames 17--84 in two passes of 49 frames with its released sampling (50 steps, guidance 6). SPMem also takes a text prompt, which is captioned from the input video.

\myparagraph{SPMem + write-back}
One streaming session starts from the input video and generates $A$, then $B$, so that $A$'s frames are in memory when $B$ is generated (released settings: 49-frame chunks, 5 conditioning frames, 10 retrieved keyframes). The released code estimates depth and poses of its input video; as GEN3C, SPMem and Lyra 2.0 read true depth, we give it the true depth and poses of the input video, and for generated frames its own depth estimate, scaled to the true depth of the input video.

\myparagraph{SEVA~\cite{zhou2025stable}}
SEVA receives 32 posed images: the true frames 0--16 and 15 frames spread evenly over the input video, at $576\times576$ with a $90^\circ$ field of view, and generates frames 17--84 with its semi-dense recipe (guidance 3, trajectory prior). It receives no depth.

\myparagraph{Lyra 2.0~\cite{shen2026lyra2}}
\enlargethispage{\baselineskip}Lyra's spatial memory is seeded with the true frames 0--16 and the 85 input frames with their true depth. We generate $A$, then $B$ in the same session, so that $B$'s memory also holds $A$'s generated frames with Lyra's own depth estimate. Frames are $832\times480$ with a $90^\circ$ field of view, in 80-frame chunks.

\section{Experiments and results}
\label{sec:results}

\subsection{Agreement and fidelity at identical poses}
\label{sec:mainresults}
\cref{tab:moreagreement,tab:morefidelity} extend the metrics of \cref{tab:headline}: SSIM, agreement on seen pixels, and fidelity over the whole trajectory.

\begin{figure*}[tp]
  \centering
  \newcommand{\identicalpart}[1]{%
  \begin{tikzpicture}
    \node[anchor=south west, inner sep=0] (im) at (0,0)
      {\includegraphics[width=0.785\textwidth]{#1}};
    \begin{scope}[x={(im.south east)}, y={(im.north west)}]
      \foreach \x/\l in {0.0812/A, 0.2462/B, 0.4175/A, 0.5825/B, 0.7538/A, 0.9188/B}
        \node[fhead] at (\x, 1) {$\l$};
      \node[flab] at (0, 0.9390) {Ground\\Truth};
      \node[flab] at (0, 0.8136) {PanoPact\\(Ours)};
      \node[flab] at (0, 0.6881) {Ours\\w/o fill};
      \node[flab] at (0, 0.5627) {GEN3C};
      \node[flab] at (0, 0.4373) {SPMem};
      \node[flab] at (0, 0.3119) {SPMem +\\write-back};
      \node[flab] at (0, 0.1864) {SEVA};
      \node[flab] at (0, 0.0610) {Lyra 2.0};
    \end{scope}
  \end{tikzpicture}\par\vspace{5pt}}
  \identicalpart{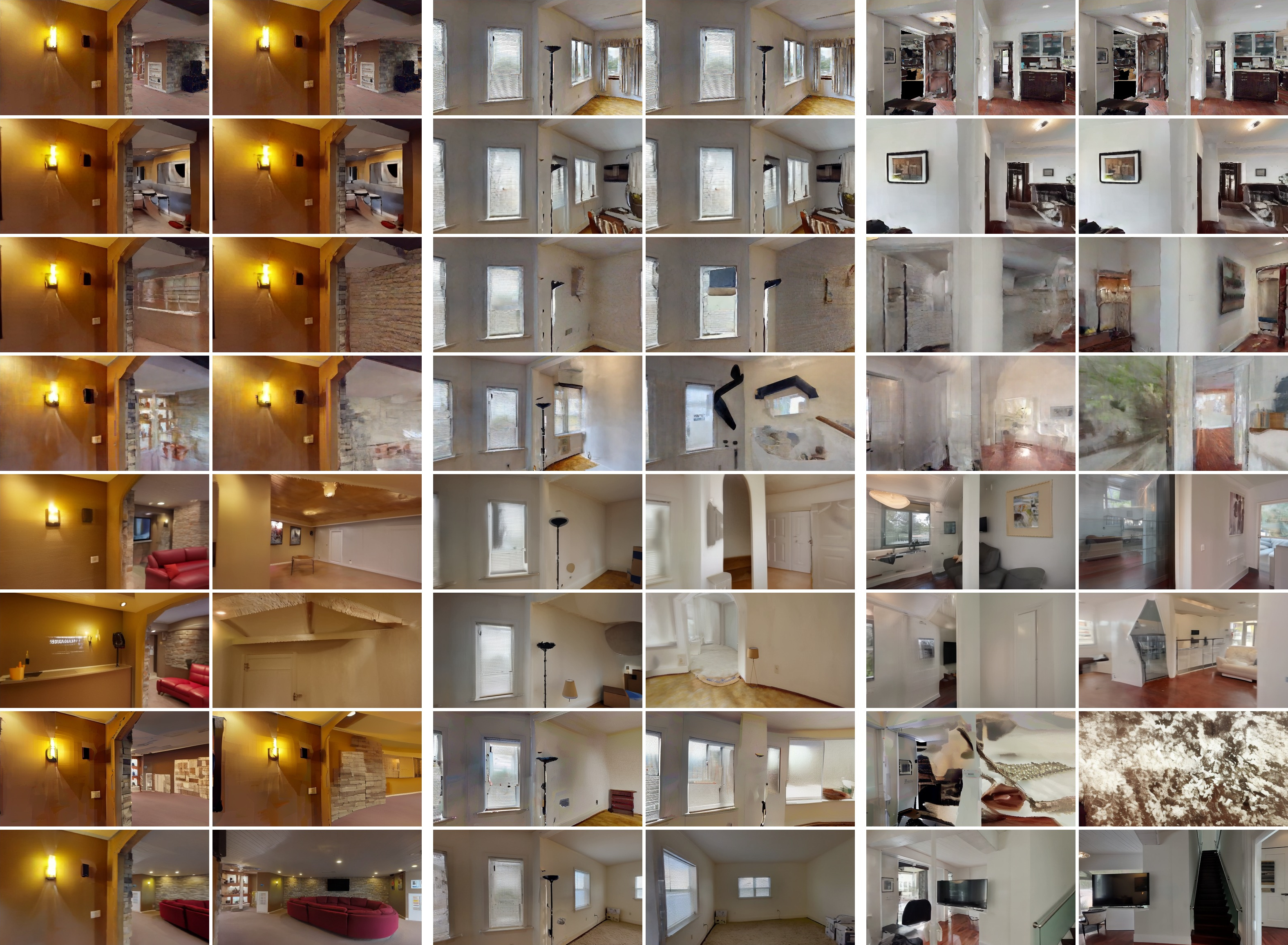}
  \identicalpart{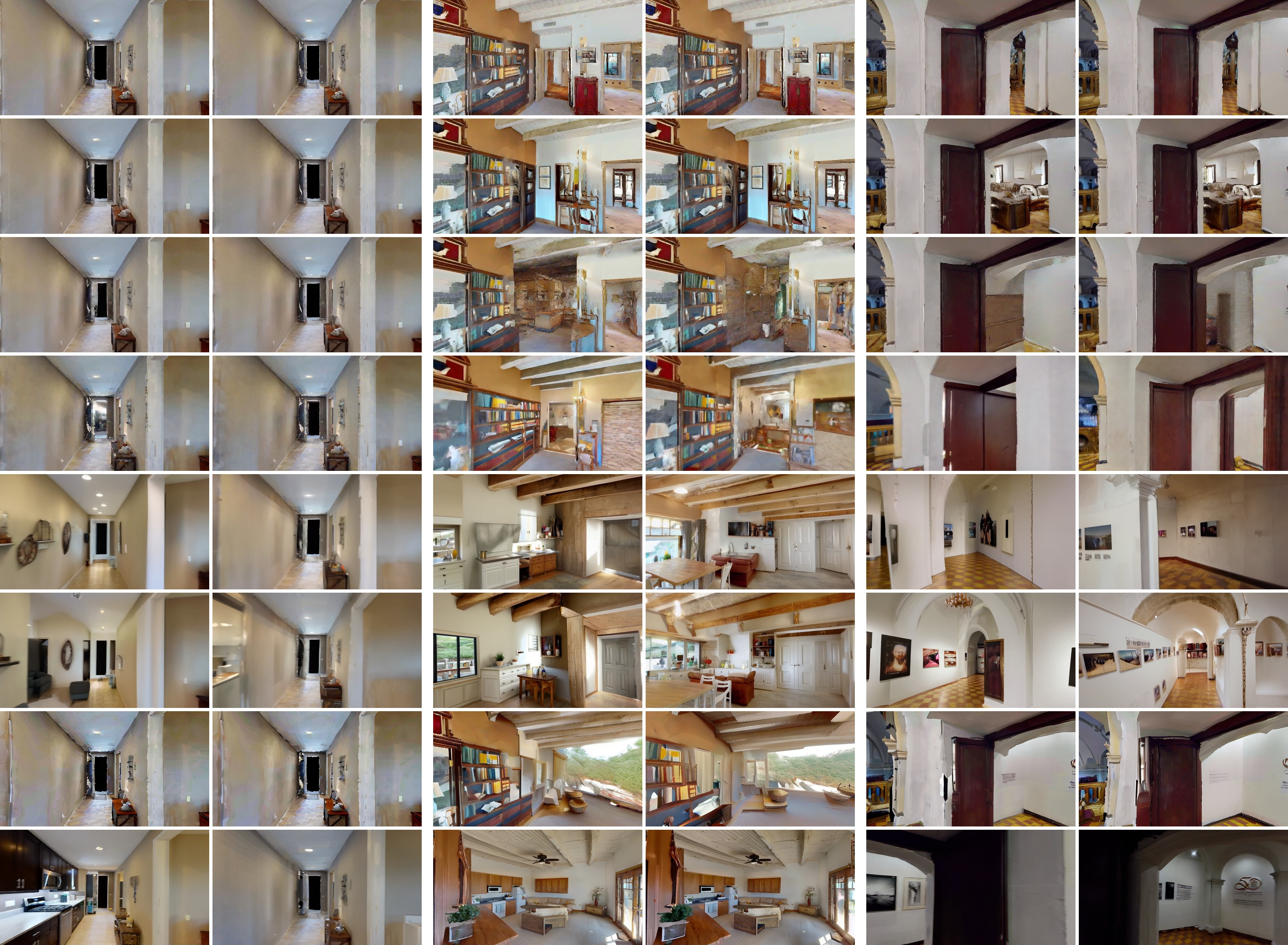}
  \caption{\textbf{Trajectories $A$ and $B$ at the same pose, all methods}, at the first frame of the shared segment. Top: the pairs of \cref{fig:identical}, adding SPMem, SPMem + write-back and SEVA; bottom: three further houses. Ours shows the same content in $A$ and $B$ in all six pairs.}
  \label{fig:identicalall}
\end{figure*}

\myparagraph{Agreement}
As in PSNR and LPIPS, ours and Lyra 2.0 agree best in SSIM, and the other methods lie close together. On seen pixels, too, the videos along $A$ and $B$ differ for every baseline (15.6 to 24.7\,dB), although the input video shows this part of the scene; ours agrees at 33.2\,dB, as both videos read the same panoramas. \cref{fig:identicalall} shows six pairs with all methods.

\myparagraph{Per-house results}
Ours agrees best in every house, at 27.8 to 37.7\,dB, against 16.4 to 24.7\,dB for the best baseline of each house; the smallest margin is 7.6\,dB.

\myparagraph{Fidelity on seen pixels over the whole trajectory}
\cref{tab:headline} scores fidelity on the 30 shared frames. \cref{tab:morefidelity} additionally scores all generated frames 17--84 of $A$ and $B$, once in the common view and once on each method's full frame at its native resolution (GEN3C $1280\times704$, SPMem $720\times480$, SEVA $576\times576$, Lyra 2.0 $832\times480$, ours $512\times512$), against the true frame rendered at that resolution and field of view. In PSNR the ranking does not change; in LPIPS, ours and Ours w/o fill stay ahead of every baseline.

\begin{table}[t]
  \centering
  \caption{\textbf{Fidelity on seen pixels.} 55--84: frames where $A$ and $B$ have identical poses; 17--84: all generated frames. Common: the view all methods share; native: each method's full frame. Ours leads every external baseline in every setting, and the fill costs at most 0.24\,dB.}
  \footnotesize
  \setlength{\tabcolsep}{2.5pt}
  \begin{tabular}{@{}l cc cc cc@{}}
    \toprule
    & \multicolumn{2}{c}{55--84, common} & \multicolumn{2}{c}{17--84, common} & \multicolumn{2}{c}{17--84, native} \\
    \cmidrule(lr){2-3}\cmidrule(lr){4-5}\cmidrule(l){6-7}
    method & PSNR$\uparrow$ & LPIPS$\downarrow$ & PSNR$\uparrow$ & LPIPS$\downarrow$ & PSNR$\uparrow$ & LPIPS$\downarrow$ \\
    \midrule
    \multicolumn{7}{@{}l}{\emph{without write-back}} \\
    GEN3C & 16.87 & 0.511 & 18.50 & 0.418 & 18.21 & 0.531 \\
    SPMem & 14.20 & 0.663 & 16.35 & 0.519 & 16.34 & 0.546 \\
    SEVA & 15.34 & 0.544 & 16.37 & 0.441 & 17.10 & 0.449 \\
    Ours w/o fill & \textbf{18.73} & 0.416 & \textbf{20.15} & \textbf{0.314} & \textbf{21.44} & \textbf{0.288} \\
    \midrule
    \multicolumn{7}{@{}l}{\emph{with write-back}} \\
    SPMem + write-back & 13.35 & 0.699 & 14.87 & 0.578 & 14.91 & 0.600 \\
    Lyra 2.0 & 13.27 & 0.612 & 14.72 & 0.510 & 14.59 & 0.546 \\
    \midrule
    \methodname (Ours) & 18.70 & \textbf{0.412} & 19.91 & 0.316 & 21.20 & 0.289 \\
    \bottomrule
  \end{tabular}
  \label{tab:morefidelity}
\end{table}

\subsection{Viewpoint shift in detail}
\label{sec:shiftdetail}
\label{sec:allpix}
\cref{tab:headline} scores agreement under a viewpoint shift only on unseen pixels. \cref{tab:allpix} scores the same comparison on every pixel of the frame, seen and unseen: ours still agrees best at every shift, in both metrics, and better than Lyra 2.0 in 9, 9 and 10 of the 10 houses at 10, 25 and 50\,cm (LPIPS).

\subsection{Quality of the panoramas}
\label{sec:panoquality}
We compare each of the 66 generated panoramas (22 houses) with the true panorama at its position, separately on the part the input video saw and on the filled rest. Generating the panoramas in sequence makes the panoramas agree with each other at 21.2\,dB on space both filled, against 15.3\,dB when generated independently (\cref{sec:ablations}). Fidelity to true panoramas stays on the same level, within 0.15\,dB of independent generation (LPIPS within 0.01), on the seen and on the filled part.

\begin{table}[t]
  \centering
  \caption{\textbf{Agreement between $A$ and $C$ at a viewpoint shift, on all pixels} instead of the unseen pixels of \cref{tab:headline}, with $A$ reprojected using the true geometry. Ours still agrees best at every shift.}
  \footnotesize
  \setlength{\tabcolsep}{3pt}
  \begin{tabular}{@{}l ccc ccc@{}}
    \toprule
    & \multicolumn{3}{c}{LPIPS$\downarrow$} & \multicolumn{3}{c}{PSNR$\uparrow$} \\
    \cmidrule(lr){2-4}\cmidrule(l){5-7}
    method & 10 & 25 & 50\,cm & 10 & 25 & 50\,cm \\
    \midrule
    \multicolumn{7}{@{}l}{\emph{without write-back}} \\
    GEN3C & 0.488 & 0.512 & 0.529 & 15.13 & 14.75 & 14.21 \\
    SPMem & 0.583 & 0.599 & 0.616 & 14.90 & 14.52 & 14.26 \\
    SEVA & 0.497 & 0.515 & 0.550 & 14.79 & 14.25 & 13.69 \\
    Ours w/o fill & 0.465 & 0.474 & 0.506 & 18.10 & 16.26 & 16.09 \\
    \midrule
    \multicolumn{7}{@{}l}{\emph{with write-back}} \\
    SPMem + write-back & 0.607 & 0.610 & 0.618 & 14.48 & 14.64 & 14.44 \\
    Lyra 2.0 & 0.320 & 0.420 & 0.505 & 16.65 & 15.00 & 13.77 \\
    \midrule
    \methodname (Ours) & \textbf{0.147} & \textbf{0.212} & \textbf{0.299} & \textbf{20.71} & \textbf{18.60} & \textbf{16.56} \\
    \bottomrule
  \end{tabular}
  \label{tab:allpix}
\end{table}

\subsection{Grounding from true panoramas and true depth}
\label{sec:truegrounding}
    \cref{tab:truegrounding} details the comparison of \cref{sec:ablations}: the stored panoramas are replaced by true panoramas with true depth, or only their depth by the true depth. True panoramas raise fidelity, by 10.7\,dB on unseen and 5.5\,dB on seen pixels, but not agreement. Along $A$ and $B$ the warp is identical at every shared frame, so the two videos can differ only where the warp leaves holes. True depth leaves more holes than our estimated depth. Read with true depth, our panoramas agree only at 30.30\,dB, the level of true panoramas (30.75\,dB), so our higher agreement comes from the estimated depth, not from the generated content.

\subsection{Other settings}

\subsubsection{Dynamic scene}
\label{supp:dynamic}
The setup of \cref{sec:dynamic} in detail. A person crosses a room of a held-out house while the camera moves on its own path. Panoramic grounding generates the room, stored as one panorama, from an input video that looks around the room and in which the person is masked out. The stored panorama is then turned into a panoramic video: at every frame, the person is placed into it with its true mask and depth. Grounded video generation reads this panoramic video at the time of each frame.

\begin{table}[t]
  \centering
  \caption{\textbf{Grounding from true panoramas and true depth.} True panoramas raise fidelity, but not agreement.}
  \footnotesize
  \setlength{\tabcolsep}{2.5pt}
  \begin{tabular}{@{}l cc cc c@{}}
    \toprule
    & \multicolumn{2}{c}{agreement} & \multicolumn{2}{c}{fidelity, unseen} & seen \\
    \cmidrule(lr){2-3}\cmidrule(lr){4-5}\cmidrule(l){6-6}
    grounding & PSNR$\uparrow$ & LPIPS$\downarrow$ & PSNR$\uparrow$ & LPIPS$\downarrow$ & PSNR$\uparrow$ \\
    \midrule
    \begin{tabular}[t]{@{}l@{}}ours, on true panoramas\\+ true depth\end{tabular} & 30.75 & .046 & 22.65 & .188 & 24.20 \\
    our panoramas + true depth & 30.30 & .059 & 12.00 & .611 & 18.66 \\
    \methodname (Ours) & 32.90 & .038 & 11.93 & .633 & 18.70 \\
    Ours w/o fill & 16.90 & .528 & 12.86 & .654 & 18.73 \\
    \bottomrule
  \end{tabular}
  \label{tab:truegrounding}
\end{table}

\subsubsection{Replica}
The Replica result of \cref{sec:consistency} uses apartment\_0, apartment\_1 and frl\_apartment\_0, with 3, 2 and 3 pairs, built by the trajectory rules of \cref{sec:protocol}, and the same models, settings and scoring as on HM3D. We render the textured meshes with Habitat. Replica's scans have holes, so the 5\% limit on pixels without surface is not applied (in frl\_apartment\_0 the missing part of the ceiling alone covers about a quarter of each frame; in apartment\_1 we cap it at 10\% per trajectory), and these pixels are excluded from scoring. Ours agrees at 29.2\,dB against 13.2\,dB for Ours w/o fill; the gain is 16.2, 18.5 and 13.4\,dB in the three scenes, in this order, and positive in all 8 pairs.